\documentclass[11pt,a4paper,twocolumn]{article}
\usepackage[margin=25mm,top=25mm,headheight=41pt,headsep=8pt]{geometry}
\usepackage[numbers]{natbib}
\usepackage{styles/lab-preprint}
\usepackage{bm,booktabs,tabularx,microtype,titlesec}
\titleformat{\section}{\normalfont\large\bfseries}{\thesection}{0.5em}{\raggedright}
\titleformat{\subsection}{\normalfont\normalsize\bfseries}{\thesubsection}{0.5em}{\raggedright}
\titlespacing*{\section}{0pt}{1.0ex plus 0.2ex}{0.5ex}
\titlespacing*{\subsection}{0pt}{0.8ex plus 0.2ex}{0.4ex}
\newcommand{\PaperTitle}{OnCue: Reusing a Humanoid Whole-Body Policy for Precision Manipulation}
\newcommand{\PaperAuthors}{Keqi Zhu\textsuperscript{1,2,3}, Zhengyao Wang\textsuperscript{2}, Zixuan Li\textsuperscript{2}, Chenhan Xiong\textsuperscript{2},\\Haoyang Li\textsuperscript{2,3}, Liyun Yan\textsuperscript{2,3}, Yizhi Chen\textsuperscript{3,4}, Zhanxiang Cao\textsuperscript{2,3}, Yue Gao\textsuperscript{2,3,\textdagger\vphantom{*}}}
\newcommand{\PaperAffiliation}{\textsuperscript{1}Zhejiang University; \textsuperscript{2}RL\textsuperscript{2} Lab, Shanghai Jiao Tong University\\\small\textsuperscript{3}Shanghai Innovation Institute; \textsuperscript{4}Tongji University}
\renewcommand{\LabName}{RL\textsuperscript{2} Lab}
\renewcommand{\LabLogoPath}{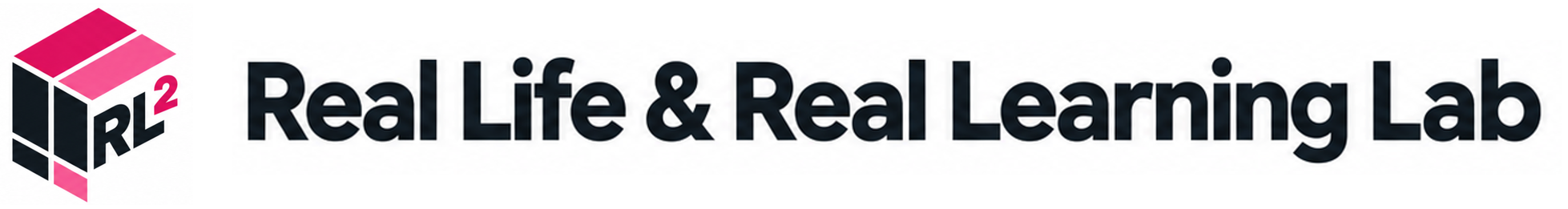}

\hypersetup{pdftitle={\PaperTitle},pdfauthor={Keqi Zhu; Zhengyao Wang; Zixuan Li; Chenhan Xiong; Haoyang Li; Liyun Yan; Yizhi Chen; Zhanxiang Cao; Yue Gao}}
\hypersetup{colorlinks=true,linkcolor=blue!45!black,citecolor=blue!45!black,urlcolor=blue!45!black}
\begin{document}
\title{\bfseries\PaperTitle}
\author{\PaperAuthors\\[4pt]\small\PaperAffiliation\\\small \textsuperscript{\textdagger}Corresponding author}
\date{}
\maketitle
\thispagestyle{labfirst}
\begin{abstract}
Whole-body controllers keep humanoids balanced, but adapting them to precision manipulation typically requires retraining. Retraining lower bodies or learning task-specific residuals is costly and range-limited, whereas directly overriding arm joints alters encoder feedback to the base policy and triggers arm-body conflict. We present \textbf{OnCue}, a deployment-time method that reuses a fixed whole-body policy alongside an independent arm controller and optional torso support. OnCue predicts the command-induced joint motion with a causal joint-response model and subtracts it from measured joint positions and velocities, leaving physical IMU feedback untouched. To catch unstable response times before deployment, we also introduce a local stability screen. Without retraining the base policy, OnCue enables a physical humanoid to pocket 18 of 24 long cut shots using only onboard sensing; across three additional simulated tasks, it completes every trial reliably where naive overriding routinely fails and matches lower-body retraining on drawing. These results enable practical policy reuse for precision tasks. Project page: \url{https://sii-k7.github.io/OnCue/}
\end{abstract}

\section{Introduction}
\begin{figure}[t]
\centering
\includegraphics[width=\linewidth]{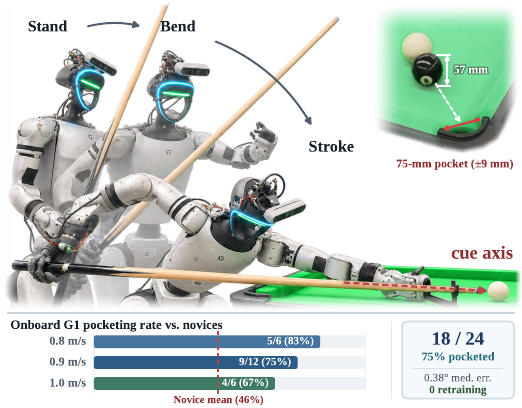}

\caption{\textbf{OnCue adapts a pretrained humanoid controller to billiards without retraining the base policy.} Background-removed Unitree~G1 captures show the cue-axis stroke, a 57-mm ball entering a 75-mm pocket ($\pm$9~mm clearance), and onboard pocketing rates vs.\ novices.}
\label{fig:teaser}
\end{figure}

Precision humanoid manipulation couples millimeter tool accuracy, floating-base balance, and bimanual coordination. Billiards makes this concrete: the robot leans over the table, bridges the cue with one hand, and drives it along the aim line with the other (Fig.~\ref{fig:teaser}). A small angular error at contact decides whether the ball reaches the pocket, and the task exposes two errors: pre-stroke misalignment and in-stroke drift.

Classical model-based control enforces world-frame targets directly via inverse kinematics, whole-body contact prioritization~\citep{sentis2006wholebody}, and preview balance planning~\citep{kajita2003biped}, but standing balance remains sensitive to modeling and contact errors. Reinforcement learning (RL) trains whole-body policies that hold footing across varied postures~\citep{peng2018deepmimic,cheng2024exbody,fu2024humanplus,truong2025beyondmimic}, including decoupled lower bodies in HOMIE~\citep{ben2025homie}, trajectory-optimized reach in AMO~\citep{li2025amo}, and world-frame hand tracking in HiWET~\citep{cao2026hiwet}; yet adapting them to precision tasks requires costly retraining, and balance degrades outside the trained arm range.

\begin{figure*}[t]
\centering
\includegraphics[width=\textwidth]{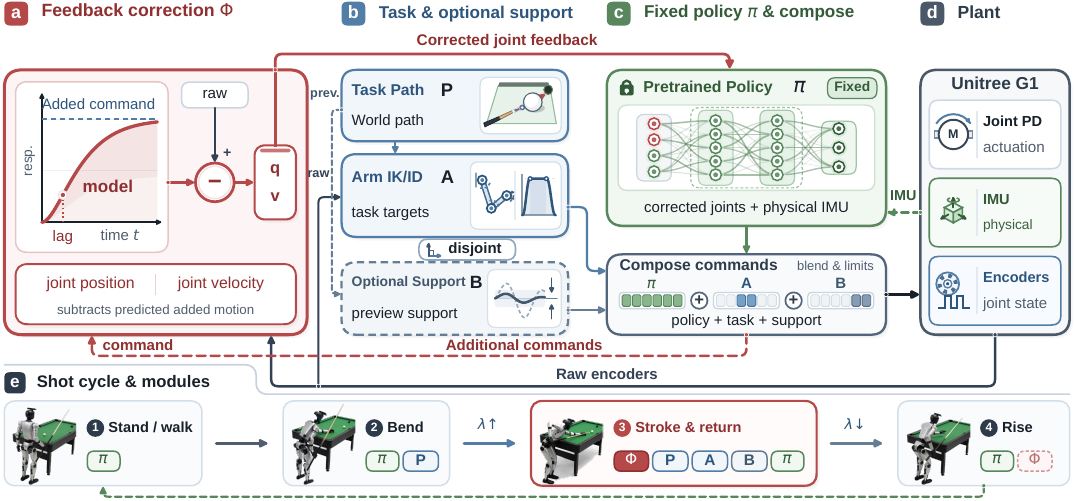}

\caption{\textbf{OnCue architecture and billiards shot cycle.} \textbf{a}, Feedback correction predicts and removes added joint motion from policy observations. \textbf{b}, A task path guides an arm controller using raw encoders, while optional support acts on separate joints. \textbf{c}, The fixed policy receives corrected joint feedback and the physical IMU; policy, task, and support commands are composed. \textbf{d}, The robot supplies actuation, IMU, and encoder feedback. \textbf{e}, Shot phases and active modules: P is the path, A the arm, B the support; the dashed correction denotes post-handback decay.}
\label{fig:framework}
\end{figure*}

Combining both paradigms is natural: a model-based arm controller drives precise tool motion while a learned policy keeps balance. DUET builds this split at training time by excluding arms from the body policy's actions~\citep{khanal2026duet}. Many pretrained policies, however, already observe and command all joints. Overriding arm targets at deployment still returns their motion through the encoders, causing the policy to shift stance or resist the task. Can these controllers share the robot while base weights remain fixed?

We present \textbf{OnCue}, a deployment-time method that predicts command-induced joint motion with a causal joint-response model and subtracts it from the policy's encoder feedback (Fig.~\ref{fig:framework}). The arm controller reads raw encoders directly, physical IMU feedback passes unchanged, and optional torso support acts on separate joints. We test two hypotheses:
\begin{itemize}\setlength{\itemsep}{0.0pt}\setlength{\topsep}{0.2pt}\setlength{\parsep}{0pt}
\item \textbf{H1 (Interference):} With the base policy, arm controller, and support fixed, subtracting predicted command response eliminates arm-body conflict, lowering lateral cue drift and raising completion over raw encoders while keeping genuine tracking errors visible to the policy.
\item \textbf{H2 (Response time):} The response time governs closed-loop behavior: a slower model leaves uncancelled conflict, an overly fast one amplifies velocity feedback into alternating oscillation, and matching actuator dynamics minimizes body sway while preserving stability.
\end{itemize}

Our main contributions are as follows:

\begin{itemize}\setlength{\itemsep}{0.0pt}\setlength{\topsep}{0.2pt}\setlength{\parsep}{0pt}
\item \textbf{Deployment-time policy reuse.} We pair a fixed whole-body policy with an independent world-frame precision arm controller and optional torso support via feedback correction for millimeter tracking without retraining.
\item \textbf{Stability analysis and screening.} We explain how overly fast response models trigger velocity-driven alternating oscillation and introduce a local stability screen via linearization to validate response times before deployment.
\item \textbf{Simulation and hardware validation.} In simulation, OnCue lifts billiards completion from 28 to 389 of 400 and matches equal-budget lower-body retraining on drawing. On hardware, OnCue enables a mocap-free Unitree~G1 to pocket 18 of 24 shots (0.38$^\circ$ median error).
\end{itemize}

\section{Related Work}
\emph{Adapting and reusing whole-body controllers.} Several works adapt whole-body controllers by building flexible interfaces at training time: HOVER distills multiple control modes into one policy~\citep{he2025hover}, Metatron learns a promptable partial-goal interface before freezing execution~\citep{tessler2026metatron}, and Mobile-TeleVision and FALCON train predictive or force-adaptive loco-manipulation policies~\citep{lu2025mobiletv,zhang2025falcon}. Other approaches pair learned control with model-based arm control, whole-body control, or MPPI~\citep{ma2022combining,cheng2025rambo,seo2026rgb}, or learn task-specific residual policies atop tracking controllers~\citep{johannink2019residual,zhao2025resmimic,seo2026resgac}. At deployment, ConstrainedMimic adjusts references to enforce constraints~\citep{morton2026constrained}.

\emph{Predicting and canceling command effects.} In classical control, Smith predictors~\citep{smith1957closer} and internal model control~\citep{garcia1982imc} cancel predicted actuator effects within linear feedback loops. Biological efference copy uses forward models in an analogous role~\citep{miall1996forward}, inspiring robot gaze stabilization~\citep{habra2017reafferences} and adaptive biped walking in RunBot~\citep{schroder2010runbot}. Within RL, ADAPT feeds analytically estimated disturbances to the policy~\citep{lyu2026adapt}.

\emph{Precision and whole-body balance.} Robotic pool used gantry and dual-arm systems~\citep{greenspan2008pool,nierhoff2011pool}, while humanoid table tennis~\citep{su2025hitter} and legged badminton~\citep{ma2025badminton} couple high-speed striking with whole-body stance control.

In contrast, OnCue operates at the observation interface of an existing fixed whole-body policy: it adapts deployment-time command-response cancellation to nonlinear RL policies without retraining, and evaluates both pre-stroke alignment and in-stroke drift on humanoid billiards.

\section{Method}
\label{sec:methodology}
An independent arm controller can compete with a fixed whole-body policy when the policy observes motion caused by the arm command as well as genuine tracking errors. OnCue addresses this interface rather than changing the policy weights (Fig.~\ref{fig:framework}).

\subsection{Policy interface}
OnCue uses a causal joint-response model to predict motion attributable to the added commands. It removes the predicted contribution from the joint position and velocity observations supplied to the whole-body policy. Policy-side kinematics are computed from the corrected observations, while the arm controller receives raw encoder measurements and the physical IMU feedback remains unchanged. Tracking errors and external disturbances therefore remain visible to the policy. Response times are calibrated against actuator behavior.

\subsection{Task execution and support}
A world-frame task path is converted into arm commands using model-based kinematics and dynamics~\citep{featherstone2008rigid}. In billiards, perception fixes the cue axis through the bridge hand, and the arm tracks a straight stroke while the torso moves. Optional open-loop support uses a preview of the arm motion to counter its effect on the body. The task and support act on separate joints, and their commands are combined with those of the fixed policy with a smooth transition at takeover and handback. Response prediction continues through handback. Implementation details will be released with the code.

\subsection{Stability and screening}
\label{sec:method-stability}
When the response model is too fast, interaction between the corrected velocity feedback and the policy can amplify alternating commands. To assess candidate response times before deployment, a local stability screen analyzes the coupled system around a completed nominal rollout. The resulting forecast is a local heuristic; its reliability on different motions must be assessed empirically.

\begin{figure}[t]
\centering
\includegraphics[width=\linewidth]{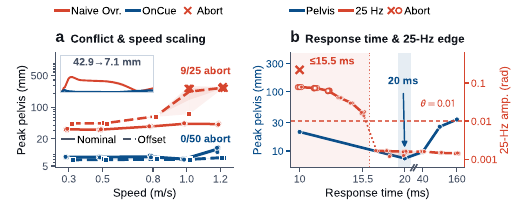}

\caption{\textbf{Feedback-correction scaling and response-time trade-off.} \textbf{a}, Peak pelvis excursion vs.\ speed (mean$\pm$SD, min--max, $n=5$/cell; 1.0-m/s time inset). \textbf{b}, Response scan: 1.0-m/s 20-ms valley (left; $n=3$/$\tau_r$; $\times$/$\circ$: 0.5-m/s, 25-Hz aborts) and 25-Hz onset across $\theta=0.01$~rad at 15.5$\to$16~ms (right).}
\label{fig:mechanism}
\end{figure}

\begin{table*}[t]
\centering
\caption{Simulation summary (bold: best per row; $f_B$: torso support). (a)~Billiards, $f_B$ on (medians). (b)~Feedback $\times f_B$ at 0.5 and 1.0~m/s (RMS over completed runs). (c)~Transfer, $f_B$ off: falls and median completed hand RMS in mm (Draw~1.8$\times$: left/right; Reach: 5 durations for Naive Ovr./OnCue, 2~s for Zero-Mask/Freeze; Hold: estimated/true pose; *: 16/20 completed).}
\label{tab:sim-summary}

\setlength{\tabcolsep}{0pt}\renewcommand{\arraystretch}{1.01}\scriptsize
\begin{minipage}[t]{0.49\textwidth}\centering
\begin{tabular*}{\linewidth}[t]{@{\extracolsep{\fill}}lrrr@{}}\toprule
\multicolumn{4}{@{}l}{\emph{(a) Billiards delivery (400/mode)}\vphantom{$f_B$}} \\
Metric\vphantom{$f_B$} & Naive Ovr. & OnCue & Arm-only \\\midrule
Completed (own start) $\uparrow$ & 28 & 389 & \textbf{399} \\
Completed (common) $\uparrow$ & 0 & \textbf{116} & 111 \\\midrule
Peak pelvis (mm) $\downarrow$ & 46.24 & 7.48 & \textbf{6.32} \\
Added lat.\ drift (mm) $\downarrow$ & 7.70 & 2.17 & \textbf{2.16} \\
Total lat.\ offset (mm) $\downarrow$ & 43.27 & 12.96 & \textbf{12.74} \\\bottomrule
\end{tabular*}
\end{minipage}\hfill
\begin{minipage}[t]{0.49\textwidth}\centering
\begin{tabular*}{\linewidth}[t]{@{\extracolsep{\fill}}lrr@{}}\toprule
\multicolumn{3}{@{}l}{\emph{(b) Feedback $\times$ $f_B$ (20/cell; mm)}} \\
Metric & $f_B$ off & $f_B$ on \\\midrule
Naive Ovr.\ pelvis RMS $\downarrow$ & 36.25 & 33.55* \\
Naive Ovr.\ completed $\uparrow$ & \textbf{20/20} & 16/20 \\\midrule
OnCue pelvis RMS $\downarrow$ & 8.21 & \textbf{4.31} \\
OnCue completed $\uparrow$ & 20/20 & 20/20 \\
OnCue cue-tip peak $\downarrow$ & \textbf{6.41} & 6.56 \\\bottomrule
\end{tabular*}
\end{minipage}
\par\medskip
\begin{minipage}[t]{\textwidth}\centering
\begin{tabular*}{\linewidth}[t]{@{\extracolsep{\fill}}lcccc@{}}\toprule
\multicolumn{5}{@{}l}{\emph{(c) Cross-controller ($f_B$ off; falls $\downarrow$, RMS mm $\downarrow$)}} \\
Task\vphantom{$f_B$} & Naive Ovr. & Zero-Mask & Freeze & OnCue \\\midrule
Draw 1$\times$ & 61/90 & -- & -- & \textbf{0/90} (8.6--12.1) \\
Draw 1.8$\times$ & 25/30 & 0/30 (15.8/18.2) & 0/30 (11.1/14.0) & 0/30 (\textbf{9.9}/\textbf{13.6}) \\\midrule
Reach & 150/150 & 15/30 (1158) & 0/30 (\textbf{7.24}) & 0/150 (7.35--8.03) \\
Hold (est.) & 30/30 & 0/30 (58.3) & 0/30 (59.1) & 0/30 (\textbf{53.0}) \\
Hold (true) & -- & 0/30 (8.38) & 0/30 (\textbf{8.32}) & 0/30 (8.48) \\\bottomrule
\end{tabular*}
\end{minipage}

\end{table*}

\begin{figure*}[t]
\centering
\includegraphics[width=\textwidth]{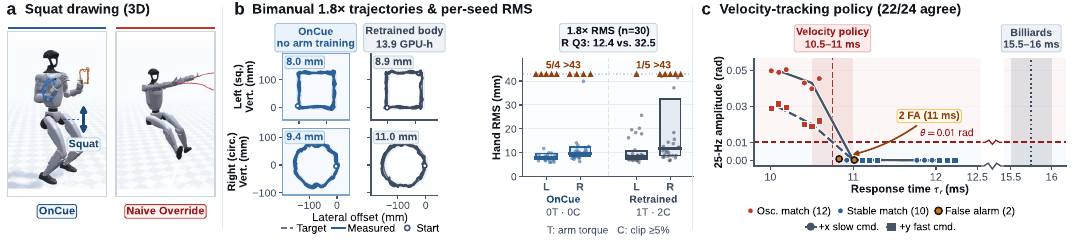}

\caption{\textbf{Transfer and stability.} \textbf{a}, 1.8$\times$ drawing: OnCue upright; Naive Override falls. \textbf{b}, 1.8$\times$ ($f_B$ off, $n{=}30$): 5-s runs nearest the median, 30k-iteration bodies (OnCue base 12.2, retrained 13.9~GPU-h); per-seed RMS (median, IQR; $>$43~mm capped). \textbf{c}, 25-Hz cliff: velocity-tracking policy vs.\ billiards.}
\label{fig:crossskill}
\end{figure*}

\section{Experiments}
We test H1 in Secs.~\ref{sec:exp-billiards}--\ref{sec:exp-transfer}, H2 in Sec.~\ref{sec:exp-stability}, and onboard G1 deployment in Sec.~\ref{sec:exp-hardware}.

\emph{Experimental setup.} All experiments use a 29-joint Unitree~G1 in MuJoCo simulation unless noted as hardware trials.

\emph{Baselines.} We compare OnCue against Arm-only (correcting only arm joints) and three simpler observation edits: Naive Override (raw encoders), Zero-Mask (default arm pose), and Freeze (fixed takeover pose). We also compare against task-specific residual policies trained on billiards (ResGAC~\citep{seo2026resgac}) and, on transfer tasks, lower-body policies retrained under randomized arm motions~\citep{ben2025homie,li2025amo}.

\subsection{Billiards delivery and torso support}
\label{sec:exp-billiards}
\emph{Isolating feedback correction.} We hold the base policy, cue path, PD gains, and torso support fixed across four stances at 0.8--0.9~m/s (Table~\ref{tab:sim-summary}a); a stroke passes if it travels $132\pm5$~mm, returns within 10~mm, and stays upright.  Under Naive Override, the policy resists cue motion, failing most trials with severe torso recoil. OnCue lifts own-start completion nearly fourteenfold and cuts median peak pelvis excursion over sixfold. From a shared origin, OnCue completes 116 strokes where Naive Override passes none; the remaining gap stems from pre-stroke stance offset rather than in-stroke lateral drift. Across speeds and offsets, Naive Override aborts 9 of 25 offset runs while OnCue completes all (Fig.~\ref{fig:mechanism}a).

\emph{Coupling with torso support.} Open-loop torso support stabilizes the body only with OnCue (Table~\ref{tab:sim-summary}b): enabling torso support cuts pelvis RMS nearly in half without hurting cue accuracy, whereas under Naive Override it offers no reliable gain and triggers four aborts, as the base policy still fights the arm commands. Although Arm-only matches or edges out OnCue on four of five metrics in Table~\ref{tab:sim-summary}a, correcting support joints cuts pelvis RMS by 27\% (6.01 to 4.40~mm) in a separate 0.8--1.0~m/s cohort under active support.

\emph{Task-specific residuals.} Our billiards-trained ResGAC~\citep{seo2026resgac} uses 200M transitions per seed (five seeds); with no task training, OnCue beats it on cue drift (2.2 versus 3.3--3.4~mm) and matches its 2.1-mm error on ResGAC's training starts.

\subsection{Transfer across controllers without base retraining}
\label{sec:exp-transfer}

\begin{figure*}[t]
\centering
\includegraphics[width=\textwidth]{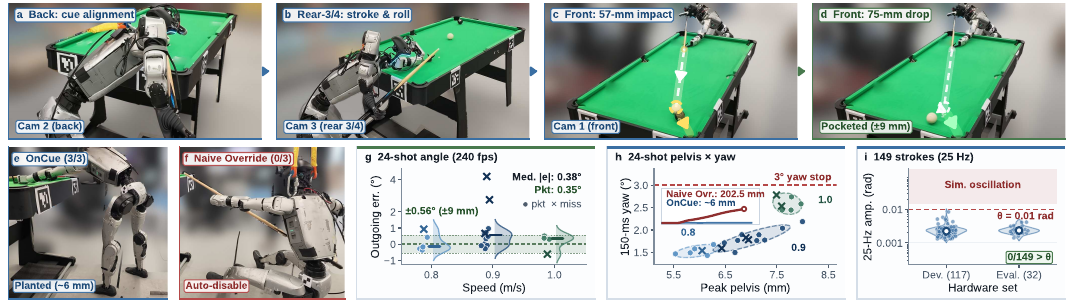}

\caption{\textbf{Unitree~G1 hardware billiards.} \textbf{a--d}, Onboard stroke (57-mm ball, 75-mm pocket). \textbf{e,f}, Live contrast (shot~3 Naive Override guard stop). \textbf{g}, 240-fps outgoing angle (23 valid impacts). \textbf{h}, Peak pelvis (leg FK) vs.\ 150-ms yaw (inset: contrast). \textbf{i}, 25-Hz amplitude (149 strokes) vs.\ $\theta$ and simulated band.}
\label{fig:hardware}
\end{figure*}

\emph{Cross-controller transfer.} Beyond billiards, we reuse the default arm response model without torso support on three policies: squat imitation for drawing, velocity tracking for standing reach, and yaw tracking for push-resistant holding; all runs use estimated base translation with ideal orientation. Over 300 paired trials, Naive Override falls 266 times while OnCue finishes every run upright (Table~\ref{tab:sim-summary}c, Fig.~\ref{fig:crossskill}a), keeping reach error under 1~cm and balance under lateral pushes.

\emph{Why not simpler observation edits?} Simpler edits fall short in different ways (Table~\ref{tab:sim-summary}c). Zero-Mask destabilizes reaching and hurts drawing, while Freeze matches OnCue on static tasks yet trails on the left hand in enlarged drawing (11.1 versus 9.9~mm), consistent with hiding real tracking errors. At mid-squat handback in 1.8$\times$ drawing, abrupt unfreezing causes a severe pelvis lurch (335~mm, one fall), whereas ramped Freeze (blending back to raw encoders) matches OnCue (35.0 versus 36.1~mm). Yet even ramped Freeze cannot cover active leg and waist support joints, which OnCue also corrects (Sec.~\ref{sec:exp-billiards}).

\emph{Comparison with body retraining.} Retraining lower bodies under randomized arms~\citep{ben2025homie,li2025amo} costs 13.5--29.5~GPU-h per controller and ties balance to the trained arm range: a retrained reaching body falls in 10 of 30 out-of-range trials, and drawing drives a retrained squat body beyond its trained range in 9 of 30 runs per size. For a fair comparison, we upgrade the Table~\ref{tab:sim-summary}c squat-imitation policy to the retrained body's 30k-iteration budget and recalibrate the arm response time on a separate generic stress test. Over 60 held-out drawing runs, OnCue then matches the retrained body in median accuracy with a tighter right-hand spread and zero torque or clipping violations (Fig.~\ref{fig:crossskill}b); its large errors occur only on low starts (Sec.~\ref{sec:limitations}).

\subsection{Response-time trade-off and local stability screening}
\label{sec:exp-stability}

\emph{Response-time trade-off and velocity pathway.} Direct subtraction and one-step delay always diverge, showing fixed delay cannot replace joint dynamics. Sweeping the arm response time traces a clear valley (Fig.~\ref{fig:mechanism}b): slower models leave uncancelled conflict, while overly fast ones amplify alternating velocity feedback into 25-Hz oscillation. Below the 15.5-ms onset, local linearization yields negative-real dominant eigenvalues matching Sec.~\ref{sec:method-stability}'s alternating mode, while position-only correction stays stable to 12~ms, supporting the velocity pathway in H2. A separate velocity-tracking policy shows the same cliff at faster response times (Fig.~\ref{fig:crossskill}c).

\emph{Pre-deployment stability screening.} From a single nominal rollout, the local stability screen matches all 22 billiards outcomes across stances and model variants,\ and tracks the velocity policy's shifted onset with zero misses, erring conservatively at the edge (Fig.~\ref{fig:crossskill}c). Calibrating baseline 25-Hz amplitude to the target motion yields over 90\% agreement on held-out squat drawing, while accuracy drops on static reaching far from that reference.

\subsection{Onboard billiards on the Unitree~G1}
\label{sec:exp-hardware}
\emph{Onboard deployment and 24-shot precision.} Our C++ controller runs onboard an Orin~NX without motion capture, using only the head RGB-D camera, encoders, physical IMU, and ArUco markers, while external high-speed video measures outgoing ball angle. On a long cut-shot test, OnCue pockets 18 of 24 shots versus 11 of 24 for five novices (Figs.~\ref{fig:teaser}, \ref{fig:hardware}a--d).\ Excluding one placement graze, valid impacts show 0.38$^\circ$ median error, with 21 of 23 shots within 1$^\circ$ and every shot inside the $\pm0.56^\circ$ pocket band sinking (Fig.~\ref{fig:hardware}g). Median pelvis excursion is 6.9~mm and the feet never step back (Fig.~\ref{fig:hardware}h).

\emph{Hardware stability and baseline contrast.} Across 149 logged strokes, sustained 25-Hz amplitude stays below the 0.01-rad threshold (median 0.0023, max 0.0084~rad; Fig.~\ref{fig:hardware} i).\ In live contrast trials, OnCue completes all three shots with planted feet and about 6~mm pelvis excursion, while Naive Override fails all three via guard auto-disable (Fig.~\ref{fig:hardware}e,f,h).

\section{Limitations and Future Work}
\label{sec:limitations}
Contact, load, or posture changes shift actuator dynamics from our fixed response model and can require recalibrating the response time. On handback, ramped Freeze already matches OnCue, leaving open where response modeling earns its complexity. Our local stability screen linearizes around one reference trajectory and loses reliability on distant motions, and because base weights remain fixed, OnCue inherits base balance limits---including low-start oscillation crossings and foot-unloading outliers on the 30k-iteration squat-imitation policy. Transfer simulations assume ideal base orientation and stationary feet, and hardware tests cover a single cut geometry with active torso support. Future work will test three boundaries:

\subsection{When does response modeling beat Freeze?}
We will pair Freeze and OnCue on 400 matched billiards starts with policy, path, guards, and ramp fixed. Each pair is scored on common-origin completion, lateral drift, and peak handback pelvis excursion against pre-specified equivalence margins, reporting all aborts. Within those margins, ramped Freeze would suffice; gains at higher speeds or larger offsets would pinpoint where response modeling pays off, while OnCue's lower drift with more guard stops would expose a precision-usability trade-off.

\subsection{Can the local stability screen transfer?}
After fixing thresholds on development trajectories, we will compare the screen against a time-varying Jacobian-product predictor across held-out tasks and policies. Matched position-only and position-plus-velocity ablations will report onset, false alarms, and misses separately. Unchanged onset without velocity correction would falsify our velocity-pathway account; shifted onset where the screen fails would support the mechanism beyond the local heuristic.

\subsection{How well does onboard performance generalize across shot regimes?}
We will extend billiards tests across multiple cut angles and stroke speeds, pairing support-on, support-off, and ramped-Freeze trials where safe. Comparing 240-fps outgoing angle error against pelvis sway and guard stops will separate aiming-calibration from whole-body coupling limits and map where feedback correction and torso support pay off on hardware.

\section{Conclusion}
OnCue enables a pretrained humanoid policy to coexist with an independent precision arm controller by predicting and subtracting command-induced joint motion while keeping base weights fixed and physical IMU feedback unmodified. Across billiards and three transfer controllers, it resolves Naive Override instability, matches equal-budget body retraining on drawing without arm training, and pockets 18 of 24 shots on a Unitree~G1. Its boundaries---handback parity with ramped Freeze, fast-model oscillation, and reference-local screening---motivate further tests of these boundaries.

\clearpage
\bibliographystyle{plainnat}
\setlength{\bibsep}{0pt}
{\scriptsize\bibliography{references}}
\end{document}